\documentclass[]{fairmeta}

\usepackage{amsmath}
\usepackage{amssymb}
\usepackage{amsfonts}
\usepackage{bbm}          %

\usepackage{enumitem}
\usepackage{float}
\usepackage{listings}
\microtypesetup{expansion=false}

\title{Preference Optimization for LLM-Native Music Recommendation}

\author[1,*]{Yihan Wu}
\author[1,*]{Longfei Yun}
\author[1,*]{Zhuosheng Liu}
\author[1]{Ziyun Xu}
\author[1]{Fei Liu}
\author[1]{Xuexin Ren}
\author[1]{Yiting Kong}
\author[1]{Mingze Gao}
\author[1]{Guohao Xiao}
\author[1]{Pengfei Wang}
\author[1]{Xiangjun Fan}
\author[1]{Wenjie Fu}
\author[1]{Hong Yan}
\author[1,\dagger]{Haoran Liu}
\author[1,\dagger]{Junfeng Pan}

\affiliation[1]{Meta Platforms, Menlo Park, CA, USA}

\contribution[*]{These authors contributed equally}
\contribution[\dagger]{Corresponding authors}

\abstract{Recommending music for content creation is highly challenging due to
extreme reward sparsity. To address this, we cast next-music recommendation as
autoregressive generation over discrete Semantic IDs using a Llama-3.2-3B
backbone, evaluating three post-training recipes from a shared SFT anchor:
Direct Preference Optimization (DPO), Group Relative Policy Optimization (GRPO),
and Self-Distillation Policy Optimization (SDPO). Testing on an industrial
platform with hundreds of millions of users reveals that only DPO improves upon
SFT at the decision-critical end, a result that holds under an alternate
Semantic-ID codebook, and at roughly $7$--$16\times$ lower computational training
cost. Conversely, the on-policy options fail, and direct entropy and
rollout-diversity measurements locate why: the low-entropy SFT anchor still
samples distinct rollouts, but not rollouts a sparse reward can tell apart, so
GRPO's group advantages vanish and SDPO's feedback-conditioned teacher never
separates from its student. Interventions that manufacture sampling diversity
without making it reward-bearing do not help and often collapse recall entirely.
Ultimately, simple preference optimization stands as a much stronger default for
sparse-reward generative recommendation than elaborate on-policy or
distillation-based architectures.}

\date{\today}
\correspondence{Haoran Liu at \email{ryan0814@meta.com}; Junfeng Pan at \email{panjunfeng@meta.com}}

\begin{document}

\maketitle

\section{Introduction}
\label{sec:intro}

\begin{figure*}[t]\centering
  \includegraphics[width=\textwidth]{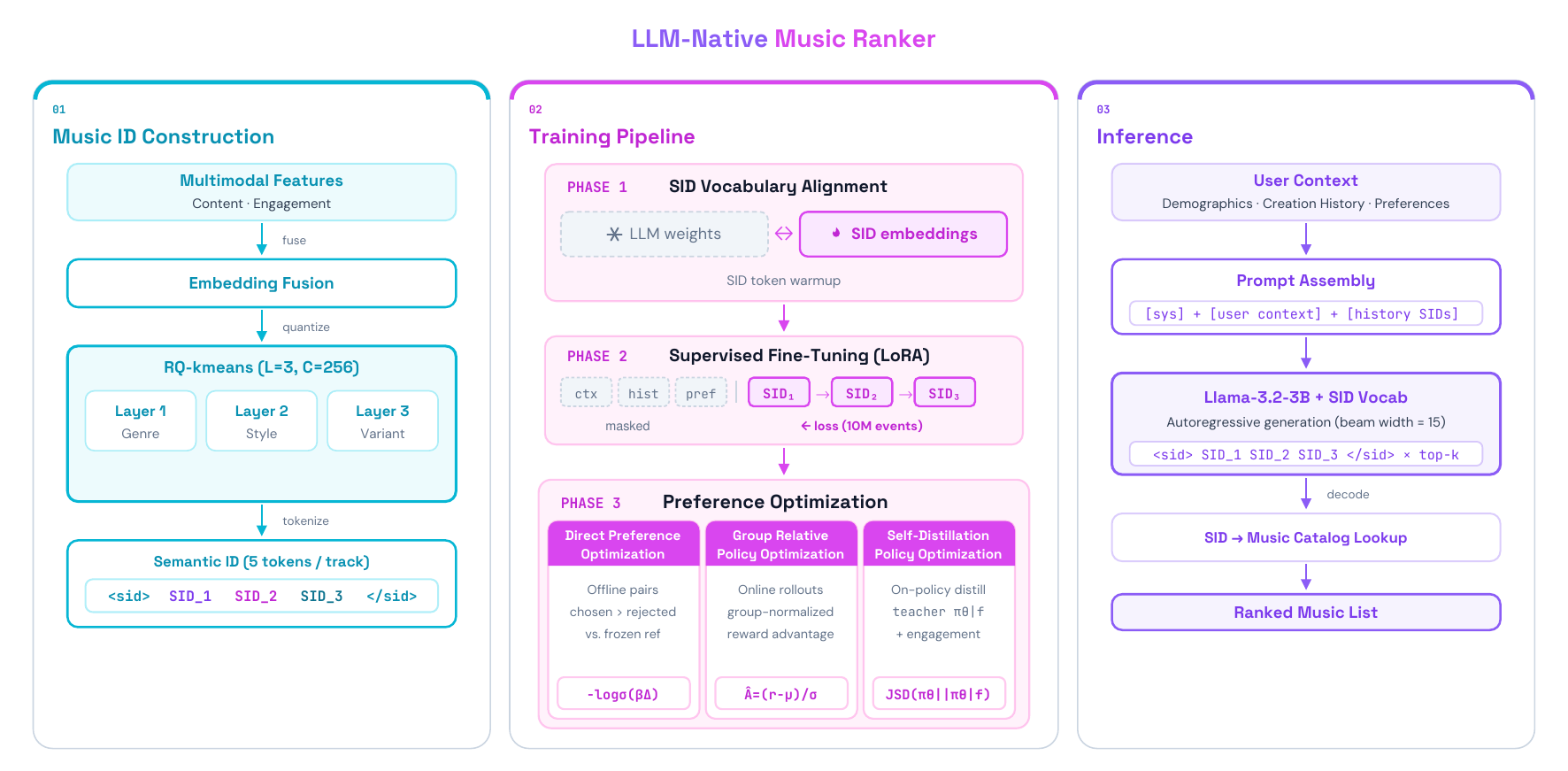}
  \caption{System architecture of the LLM-native music ranker.
    \textbf{(Left) Music ID construction:} content and engagement features are
    fused into one track embedding and quantized by a
    three-level RQ-KMeans codebook ($L{=}3$, $C{=}256$) whose levels read as
    genre, style, and variant, turning each track into a five-token Semantic ID.
    \textbf{(Center) Training pipeline:} Phase~1 aligns the newly introduced SID
    vocabulary with the backbone; Phase~2
    fine-tunes with LoRA on next-music creation, with the prompt masked and the
    loss taken on the SID span only; Phase~3 branches into the three
    post-training recipes we compare---DPO on offline preference pairs, GRPO on
    group-normalized rewards over online rollouts, and SDPO on self-distillation
    from a feedback-conditioned copy of the model itself.
    \textbf{(Right) Inference:} the user context is assembled into a prompt,
    SIDs are decoded autoregressively under beam search (width~15), and the
    decoded IDs are looked up in the catalog to form the ranked list.}
  \label{fig:arch}
\end{figure*}

Personalized music recommendation for creation surfaces, such as short-video
platforms, differs fundamentally from recommendation for passive listening.
Users select a track not to hear it but to build content around it, and this
creation signal is extremely sparse: only a small fraction of impressed tracks
are ever used, and most users create infrequently, leaving the system with
almost no collaborative history. The result is a regime defined by two
compounding difficulties, sparse reward and cold-start users, in which
traditional discriminative ranking pipelines and standard LLM-based
recommenders both struggle to obtain a reliable learning signal.

Recent LLM4Rec methods~\citep{rajput2023recommender, kim2026fusid} address the
representation problem by mapping each item to a discrete Semantic ID via
residual quantization~\citep{douze2025faiss} and training a language model to
generate these IDs, typically with supervised fine-tuning (SFT) followed by a
post-training optimization stage. Which optimization recipe is best suited to
this sparse-reward, cold-start regime, however, remains open to systematic
exploration. In this work, we focus on three distinct alignment paradigms.
DPO~\citep{rafailov2023direct} offers item-level pairwise supervision and
directly updates the policy using a classification loss on preferred and
rejected candidate tracks. GRPO~\citep{shao2024deepseekmath} optimizes against
an outcome reward by sampling a group of on-policy rollouts and computing their
relative advantages via group-normalized scores. Meanwhile,
SDPO~\citep{zhao2026self, hubotter2026reinforcement} conditions the model on its
own engagement feedback to supply dense, per-token credit assignment without an
external reward model.

We evaluated those methods by building an LLM-native generative music ranker and
using it as a controlled testbed. On a shared pipeline, music Semantic IDs from
residual quantization, semantic grounding, and SFT on 13 million creation events
over a Llama-3.2-3B backbone, we post-train four configurations from the same
SFT anchor, SFT-only, SFT+DPO, SFT+GRPO, and SFT+SDPO, that differ only in the
post-training stage. We evaluate them on a held-out split scored by exact-match
and hierarchical Recall.

Surprisingly, only DPO improves on the SFT anchor, and only at the
decision-critical end of the ranking: it gives the best top-1 recall and the
best genre-level hierarchical accuracy, with the trade-off of some coverage at larger
cutoffs. GRPO only
matches SFT. SDPO, the method that should have benefited most, regresses at
every cutoff and every Semantic-ID level, losing roughly 5 points at the coarse
genre level. We trace both on-policy failures to a single root cause, the
low-entropy policy that SFT produces, and support it with direct entropy and
diversity measurements rather than assertion. The measurements sharpen the
mechanism: after SFT the policy is low-entropy (1.68 nats/token) but its
rollouts are not literal duplicates---all eight rollouts in a GRPO group are
distinct and parse to valid Semantic IDs. What is missing is
\emph{reward-bearing} diversity. Those distinct candidates are almost all wrong,
and under a sparse three-level reward the wrong ones score identically, so the
group advantages vanish and the GRPO loss is exactly zero in 65\% of steps.
Neither raising the rollout count to 32 nor five further interventions restores
learning; tellingly, nucleus sampling and KL regularization both succeed at
producing near-100\% unique candidates and both drive exact-SID recall to zero.
The same anchor collapses SDPO's self-teacher onto its student: conditioning the
frozen SFT on a feedback block barely changes its output, so the
teacher--student overlap saturates and the advantage on the overlap tokens that
carry the gradient sits at essentially zero, drifting the policy below SFT,
consistent with recent findings~\citep{li2026rethinking}. A structural factor
compounds both: the Semantic-ID hierarchy concentrates almost all recoverable
signal at the coarse genre level that SFT already captures, leaving little
headroom for any token-level method to exploit. The ordering survives a change
of SID codebook ($512{\times}3$), and DPO
achieves it at roughly $7$--$16\times$ lower computational training cost than the on-policy recipes.
Our contributions are:
\begin{enumerate}[leftmargin=*, nosep]
    \item an industrial study of post-training for an LLM-native music ranker under extreme sparsity and cold start, comparing SFT, DPO, GRPO, and SDPO from a shared anchor offline and online, against four non-generative music-recommendation baselines, and across two SID codebook configurations;
    \item the finding that the simplest recipe (DPO) is the only one that improves on SFT, and only at the decision-critical end, while the more elaborate on-policy and self-distillation recipes fail to help or actively regress at many times the computational training cost; and
    \item a mechanistic account, grounded in measured policy entropy, rollout diversity, and teacher--student dynamics---and stress-tested with five interventions that deliberately try to rescue GRPO---of why these methods fail in the sparse, low-entropy regime, yielding a practical default for sparse-reward LLM4Rec.
\end{enumerate}

\section{Related Work}
\label{sec:related}

\paragraph{Generative Recommendation.}
Generative recommendation~\citep{yun2026decoding} has emerged as a promising alternative to traditional multi-stage filtering. A core component of this paradigm is the development of item identifiers that capture both semantic and collaborative information~\citep{rajput2023recommender}. Research such as \textit{MusicRec}~\citep{Zhao2026MusicRecMS} and \textit{FusID}~\citep{kim2026fusid} highlights the importance of multimodal fusion (textual and audio) in creating robust music embeddings~\citep{kim2026fusid}. Discretization techniques like Residual Quantized Variational Autoencoders (RQ-VAE)~\citep{lee2022autoregressive} or RQ-kmeans~\citep{douze2025faiss} are commonly employed to map these continuous embeddings into codebooks suitable for LLM processing. Because this quantization is many-to-one, distinct items can collide on the same identifier; \citet{liu2026beyond} show that such collisions cap recall in creator recommendation and instead assign each creator its own vocabulary token trained end-to-end.

\paragraph{Positioning Against Music Recommenders.}
The two closest systems to ours both build multimodal semantic identifiers for
music and report Recall@$K$ for generative retrieval, and both locate their
contribution in the identifier. \textit{MusicRec}~\citep{Zhao2026MusicRecMS}
enriches semantic IDs with collaborative signals, and
\textit{FusID}~\citep{kim2026fusid} fuses textual and audio modalities into the
identifier space; in each case the post-training stage is held fixed while the
identifier is varied. Our study is the complement: we hold the SID construction
fixed (RQ-KMeans over engagement-grounded multimodal embeddings) and vary only
the post-training stage, which isolates a factor those systems do not measure.
The two findings are compatible and address different halves of the same
pipeline---and \S\ref{sec:exp:robust} shows that our conclusion is stable across
codebook configurations, so it does not hinge on the identifier choice that
those systems optimize. Further back, \citet{vandenoord2013deep} established
content-based music recommendation as the response to the cold-start and
collaborative-sparsity regime that also motivates our work, using learned audio
content to score tracks with no usage history. We attack the same sparsity from
a generative angle: engagement-grounded semantic IDs make the content signal
addressable by an autoregressive language model, and preference optimization
then decides how the residual sparse feedback is best consumed. Relative to all
three, our contribution is empirical and mechanistic rather than
representational---which recipe survives extreme reward sparsity at
scale, and why the on-policy ones do not.

\paragraph{Preference Optimization and Distillation.}
Reinforcement learning has become the dominant post-training paradigm for LLMs~\citep{guo2025deepseek,team2025kimi,olmo2025olmo,jaech2024openai,lambert2024tulu}. RLVR methods such as GRPO~\citep{shao2024deepseekmath} optimize policy gradients against outcome rewards, but rely on sparse, scalar reward signals that create a credit-assignment bottleneck. Process reward models (PRMs)~\citep{setlur2024rewarding} attempt to provide step-level rewards, but require training a separate model with significant memory overhead. In the recommendation domain, DPO~\citep{rafailov2023direct} adapts pairwise preference learning from RLHF, treating selected items as preferred over rejected ones. However, DPO operates at the item level and does not decompose across the multi-token autoregressive item ID prediction.

\begin{figure*}[t]\centering
  \includegraphics[width=\textwidth]{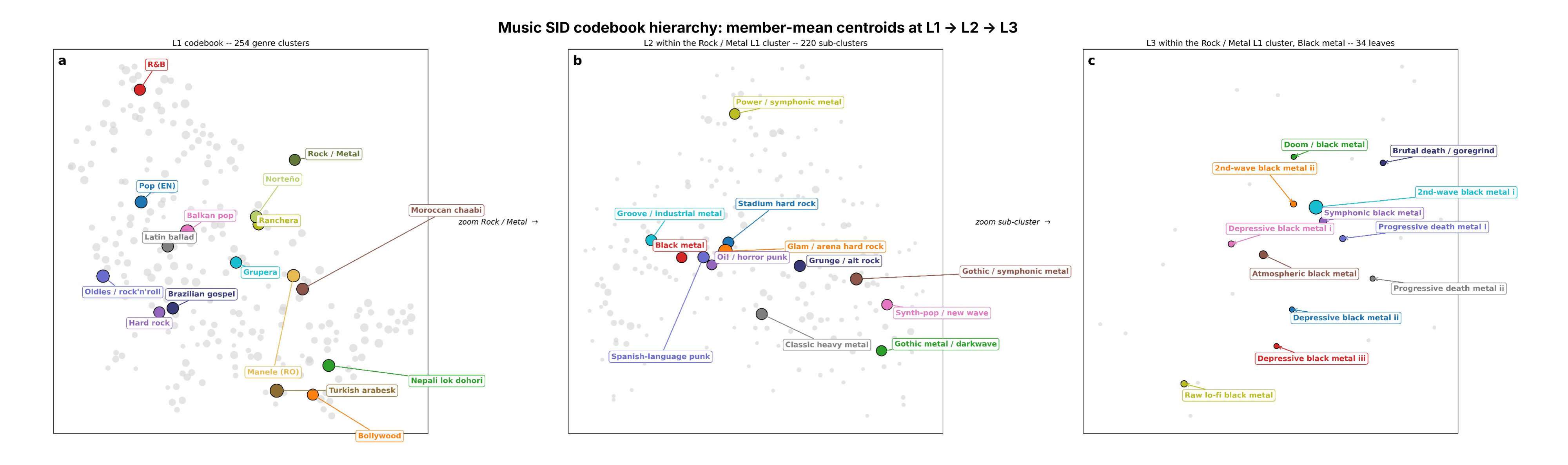}
  \caption{Music SID codebook hierarchy in the music embedding space.
    \textbf{(a)} The L1 centroids partition the catalog into broad,
    well-separated genre clusters. \textbf{(b)} Fixing a single L1 genre and
    expanding its L2 children splits that genre into finer stylistic
    sub-clusters rather than re-shuffling tracks across genres.
    \textbf{(c)} Fixing an L1+L2 prefix, the L3 leaves separate near-identical
    tracks at the finest level of the hierarchy. The codebook is organized
    coarse-to-fine, from genre at L1 to fine-grained variant at L3.}
  \label{fig:codebook}
\end{figure*}

On-policy distillation offers an alternative that avoids both limitations. By generating rollouts from the student and distilling against a teacher's distribution, it addresses the train-test distribution mismatch of offline methods~\citep{agarwal2024policy,gu2024minillm,lu2025onpolicydistillation}, while the teacher can be the model itself, incurring no additional parameters unlike PRMs. Classical distillation transfers capabilities from a stronger teacher to a smaller student~\citep{hinton2015distilling,romero2015fitnets,kim2016sequence,sanh2019distilbert}; we adapt the on-policy variant to recommendation, where engagement outcomes (which track was selected for creation) serve as the feedback signal that transforms the model into its own teacher.

\section{Method}
\label{sec:method}

This work casts next-music recommendation for creation as autoregressive
sequence generation over discrete music identifiers. On a shared pipeline,
semantic grounding followed by supervised fine-tuning (SFT) of a
Llama-3.2-3B~\citep{grattafiori2024llama} backbone, we post-train three methods
from the same SFT anchor and ask which is suited to the sparse-reward,
cold-start regime: DPO, GRPO, and SDPO. Rather than proposing a single recipe,
we pair each method with the structural precondition it requires to improve on
the anchor, so that the experiments (\S\ref{sec:exp}) can test directly whether
that precondition holds. We formalize the item representation
(\S\ref{sec:method:sid}) and the shared model, vocabulary, and SFT anchor
(\S\ref{sec:method:model}); we then present the three objectives and their
preconditions (\S\ref{sec:method:baselines}) together with the dense
hierarchical reward shared by the on-policy methods; finally we define the
training-dynamics diagnostics, policy entropy, group-correct rate,
teacher--student divergence, and gradient norm, that we use to explain the
results. \autoref{fig:arch} gives an overview.

\subsection{Problem Formulation and Music Semantic IDs}
\label{sec:method:sid}

Each user $u$ is associated with the user demographics and creation history that are rendered as a text prompt $x_u$ (a system instruction followed by the user's past interactions). Given $x_u$, the system must rank catalog items by how likely the user is to use them for creation. Rather than scoring items with a discriminative head, the identifier of the next item is generated autoregressively.

\paragraph{Residual-quantized identifiers.}
Every catalog item $i$ carries a (multimodal) embedding $z_i\in\mathbb{R}^{d}$. This embedding is quantized into a \emph{music Semantic ID} (SID) with RQ-KMeans residual quantization~\citep{douze2025faiss,lee2022autoregressive} using $L{=}3$ levels and a codebook $C^{\ell}=\{c^{\ell}_1,\dots,c^{\ell}_{B}\}$ of size $B{=}256$ per level. Starting from the residual $r^{0}=z_i$, each level selects the nearest centroid and passes its residual on:

\begin{equation}
\begin{aligned}
y^{\ell} &= \arg\min_{k\in[B]} \big\lVert r^{\ell-1}-c^{\ell}_{k}\big\rVert_2,\\
r^{\ell} &= r^{\ell-1} - c^{\ell}_{y^{\ell}},
\end{aligned}
\end{equation}

yielding the identifier $y=(y^{1},y^{2},y^{3})$ with $y^{\ell}\in\{0,\dots,255\}$. Residual quantization is inherently \emph{hierarchical}: a level-$\ell$ code is defined only in the residual subspace left by levels $1{:}\ell{-}1$, so a code $y^{\ell}$ is meaningful only when its prefix $y^{1:\ell-1}$ is also correct. This property motivates the dense prefix reward \autoref{eq:reward} and the hierarchical evaluation metric below.

\paragraph{What the codebook encodes.}
We confirm the coarse-to-fine structure by projecting the music embeddings and their centroids to 2D (\autoref{fig:codebook}). L1 partitions the catalog into well-separated genres (panel a); within a genre, L2 splits style without re-mixing across genres (panel b); under a fixed L1+L2 prefix, L3 separates near-identical tracks at the finest level (panel c). The recoverable signal is thus front-loaded at L1, while the perceptually fine deeper levels are the hardest to predict, a structure we return to when explaining the results.

\paragraph{Autoregressive recommendation.}
One music is serialized as the SID token string
\begin{equation*}
\small
\begin{aligned}
&\langle\texttt{sid\_begin}\rangle\;
\langle\texttt{music\_sid\_1\_}y^{1}\rangle\;
\langle\texttt{music\_sid\_2\_}y^{2}\rangle\\
&\quad\langle\texttt{music\_sid\_3\_}y^{3}\rangle\;
\langle\texttt{sid\_end}\rangle,
\end{aligned}
\end{equation*}

and the policy $\pi_\theta$ is trained to model
\begin{equation}
\pi_\theta(y\mid x_u)=\prod_{\ell=1}^{L}\pi_\theta\big(y^{\ell}\mid x_u,\,y^{1:\ell-1}\big).
\end{equation}

At inference, candidates are decoded with beam search and the system returns the ranked list of catalog items whose SIDs match the generated sequences. The output is therefore always an \emph{existing} catalog item; the model never synthesizes audio.

\paragraph{Evaluation metric.}
Because RQ-KMeans codes are hierarchical, performance is reported as
\emph{Hierarchical Recall@$K$}: with $\hat{y}$ a generated candidate and $y$ the label, the level-$\ell$ hit is $\prod_{j\le\ell}\mathbbm{1}[\hat{y}^{j}=y^{j}]$, and Full Recall ($\ell{=}L$) coincides with exact-match Recall.

\subsection{Model and Vocabulary Expansion}
\label{sec:method:model}

The backbone is Llama-3.2-3B, whose tokenizer is expanded with the SID alphabet so that identifiers are native, single-token-per-level symbols rather than sub-word fragments. A total of $2 + L\cdot B = 770$ tokens are added: the delimiters $\langle\texttt{sid\_begin}\rangle$, $\langle\texttt{sid\_end}\rangle$
and one token $\langle\texttt{music\_sid\_}\ell\texttt{\_}k\rangle$ for every level $\ell\in[1, L]$ and code $k\in\{0,\dots,255\}$. The embedding and output projection matrices are resized accordingly, with the vocabulary padded up to the nearest multiple of $256$ for tensor-core alignment; the new rows are the only parameters initialized from scratch.

\paragraph{Semantic grounding and SFT.}
The expanded model is first \emph{semantically grounded} through continued pre-training (a token-warmup stage) so the freshly added SID embeddings are aligned with the language backbone, and then supervised fine-tuned on historical creation events, where each example pairs a user-history prompt with the SID of the track the user actually used for creation. This SFT checkpoint $\pi_{\theta_0}$ is the shared starting point and reference for \emph{all} post-training methods compared in this paper. The detailed setup is in Appendix~\ref{app:training}.

\subsection{Post-Training Methods}
\label{sec:method:baselines}
All three methods start from the same anchor $\pi_{\theta_0}$ and are adapted with
LoRA~\citep{hu2022lora}, differing only in the post-training objective. For each we
note the precondition it must satisfy to improve on the anchor.

\begin{enumerate}[leftmargin=*, nosep]
    \item DPO~\citep{rafailov2023direct} fits a sigmoid preference loss on (chosen, rejected) SID pairs against the frozen anchor. It is off-policy and sequence-level, so it cannot attribute an outcome to a specific SID level, but its gradient is independent of the policy's sampling diversity.

    \item GRPO~\citep{shao2024deepseekmath} ascends the group-normalized advantage over a group of on-policy rollouts. When no rollout in a group is correct the rewards are identical, every advantage is zero, and no gradient flows, the dominant case under sparse labels.

    \item SDPO~\citep{hubotter2026reinforcement,zhao2026self} replaces GRPO's scalar reward with a token-level distillation target the model produces for itself. The student samples $K{=}8$ on-policy rollouts $\hat{y}_k\sim\pi_\theta(\cdot\mid x)$, and the teacher is the frozen anchor $\pi_{\theta_0}$ conditioned on a feedback block $f_k$ that reveals the chosen track, so teacher and student share weights and the teacher adds no parameters. Over the SID positions we minimize an advantage-weighted Jensen--Shannon divergence between student and feedback-conditioned teacher.
\end{enumerate}
Implementation details for all three methods are in in Appendix~\ref{sec:post-train}.

\paragraph{Dense Hierarchical-Prefix Reward}
The reward must reflect RQ-KMeans' hierarchy and must be dense enough to break
ties among the mostly-wrong rollouts that dominate early training. It is defined
as the fraction of the SID's leading levels that match the label,
\begin{equation}
R(\hat{y},y)=\frac{1}{L}\sum_{\ell=1}^{L}\prod_{j=1}^{\ell}\mathbbm{1}\big[\hat{y}^{j}=y^{j}\big]
\;\in\;\Big\{0,\tfrac{1}{3},\tfrac{2}{3},1\Big\},
\label{eq:reward}
\end{equation}
i.e.\ the length of the correct prefix divided by $L$. Once a level mismatches,
deeper levels score zero even if their integer codes happen to coincide, since
under residual quantization such coincidences are not semantic agreement. This
reward is identical to the Hierarchical Recall used at evaluation
(\S\ref{sec:method:sid}), removing any train/test objective mismatch, and unlike
binary exact-match it assigns partial credit so the advantage weights of
Eq.~\eqref{eq:adv} are informative long before any rollout is fully correct.

\section{Experiments}
\label{sec:exp}
We organize the evaluation around one question: which post-training recipe helps under sparse rewards, and why. \S\ref{sec:exp:setup} describes the data, prompts, backbone choice, and baselines. \S~\ref{sec:exp:offline} reports offline recall, where only DPO improves on the SFT anchor while GRPO matches it and SDPO regresses. \S~\ref{sec:exp:robust} shows that this ordering survives a change of SID codebook. \S~\ref{sec:exp:online} confirms the offline winner with a live A/B test of the DPO ranker. \S~\ref{sec:exp:analysis} then turns to the mechanism, using entropy, rollout-diversity, and training-dynamics diagnostics---plus a set of interventions that deliberately try to rescue GRPO---to explain why the two on-policy recipes fail. \S~\ref{sec:exp:cost} reports training and serving computational cost.

\subsection{Setup.}
\label{sec:exp:setup}
\paragraph{Data.}
All data are logged music-creation events from the live creation surface, and
the pipeline consumes them in three stages (summarized in
Appendix~\autoref{tab:data}). Semantic
grounding provides a vocabulary-alignment stage for the newly introduced SID
tokens. Supervised
fine-tuning uses $12.8$M (prompt, next-track SID) examples, with the target
track removed from the rendered history (answer-conditioned masking) so the
label cannot leak through the prompt. Post-training and evaluation use a
separate pool: from a 30-day window of successful creation/share events we
extract up to five samples per active user, yielding $120$K examples
hash-partitioned (by user and sample index) into $100$K train and $20$K held-out
test. Because the partition is by hash rather than by time, both splits cover
the same window. Appendix~\ref{app:training} gives the per-stage construction
details.

\paragraph{Prompt and input construction.}
The ranking prompt uses every field available to the existing ranker: user
demographics (country, language, gender, age), followed artists where present,
and the user's prior music-creation history annotated by post type. Because a
single fixed template invites overfitting to surface form,
training prompts are augmented along four axes: section-order shuffling,
paraphrase sampling for headers and instructions, section- and item-level
dropout, and four interchangeable history-rendering styles. These augmentations
reduce dependence on any one template, but we note that they are a robustness
measure rather than a systematic input or prompt ablation, which we leave to
future work.

\paragraph{Backbone.}
We use Llama-3.2-3B because it is the choice an industrial creation surface
actually faces, where serving computational cost and latency are first-order constraints
rather than afterthoughts. Three properties matter. First, latency and computational cost: at
beam width $15$ on a surface with hundreds of millions of monthly active users,
a 3B backbone is the largest model that fits our per-request latency and
throughput compute budget at efficient GPU usage (\S\ref{sec:exp:cost}). Second, open
weights: the method expands the tokenizer with dedicated RQ-KMeans SID tokens
and runs continued pre-training, SFT, and LoRA post-training over the base
checkpoint, which requires a fully self-hostable model and removes any external
inference dependency from the serving path. Third, ecosystem maturity: the
model is well supported by our FSDP, LoRA, and vLLM stack. The
paper's claim is about which post-training recipe wins under sparse rewards;
\S\ref{sec:exp:robust} tests whether that claim survives a change of SID
codebook.

\paragraph{Configurations and metrics.}
Four configurations share the same anchor $\pi_{\theta_0}$, music-SID
construction, and grounding (\S\ref{sec:method:model}) and differ only in
post-training: SFT-only, SFT+DPO, SFT+GRPO, SFT+SDPO. Each model decodes 15
candidate SIDs per prompt with vLLM beam search (width 15), and we report
exact-match Recall@$K$ and Hierarchical Recall@1 (\S\ref{sec:method:sid});
hyperparameters are in Table~\ref{tab:hyperparams}.

\paragraph{Non-generative baselines.}
To place the generative ranker against the music-recommendation literature we
also evaluate four non-generative heuristics on exactly the same split, SID
catalog, and metric: \textbf{global popularity} (rank complete three-level SIDs
by training-set frequency; a non-personalized lower bound and the natural
cold-start fallback), \textbf{recent history} (rank the user's own history in
reverse chronological order, padded with globally popular SIDs),
\textbf{regional popularity} (rank by frequency within the same country and
language cohort, backing off to global popularity when a cohort is too small),
and \textbf{item co-occurrence} (score candidates by summed training-set
co-occurrence with each prior-creation SID; personalized candidates exist for
$30.3\%$ of test examples, the rest fall back to global popularity). No user
identifiers were exported or materialized during this evaluation.

\subsection{Offline Results.}
\label{sec:exp:offline}
\begin{table}[t]
  \centering
  \caption{Exact-match Recall@$K$ (\%) on the held-out 20K test split. A
    prediction is a hit only if the full 3-level SID matches the label. Bold
    marks the best result in each column.}
  \label{tab:main}
  \small
  \setlength{\tabcolsep}{8pt}
  \begin{tabular}{lcccc}
    \toprule
    \textbf{Method} & \textbf{R@1} & \textbf{R@5} & \textbf{R@10} & \textbf{R@15} \\
    \midrule
    SFT-only & 2.46 & 7.78 & 11.43 & 13.91 \\
    \midrule
    SFT + DPO~\citep{rafailov2023direct} & \textbf{2.71} & 7.55 & 10.98 & 13.66 \\
    \addlinespace[2pt]
    SFT + GRPO~\citep{shao2024deepseekmath} & 2.51 & \textbf{7.83} & \textbf{11.53} & \textbf{13.93} \\
    \addlinespace[2pt]
    SFT + SDPO~\citep{hubotter2026reinforcement} & 2.13 & 7.27 & 10.86 & 13.43 \\
    \bottomrule
  \end{tabular}
\end{table}

\autoref{tab:main} and~\autoref{tab:hier} report offline performance, and three findings stand out. First, \textbf{only DPO improves on the SFT anchor, and it does so at the decision-critical end}: it gives the best top-1 recall and leads at every hierarchical prefix level, with the best L1 (genre) recall, L1+L2, and full-SID hit. The preference signal sharpens the top-ranked, coarse-genre decision even though it does not win at larger cutoffs. Second, \textbf{GRPO is effectively indistinguishable from SFT}: its nominal leads at larger cutoffs are within noise and it matches SFT at every hierarchical level, so the on-policy machinery provides
nothing over the anchor. Third, \textbf{SDPO regresses across the board}, and most sharply where the signal is easiest: it loses about $5$ points at the coarse genre level and trails SFT at every cutoff, the method that should have benefited most being the only one to actively hurt. This pattern is consistent with the codebook structure of \S\ref{sec:method:sid}: most recall is decided at the well-separated L1 level, only $\sim\!7\%$ of prefixes survive to L1+L2 and $\sim\!2.5\%$ to the full SID, leaving little headroom at L1 and an irreducibly hard tail at L3. We dissect why GRPO and SDPO fail in \S\ref{sec:exp:analysis}.

\begin{table}[t]
  \centering
  \caption{Hierarchical Recall@1 (\%) on the same split. A prediction is
    credited at a level only if the entire RQ-KMeans prefix matches: L1 (genre),
    L1+L2 (genre+style), and Full (all three levels; identical to exact R@1).
    Bold marks the best result in each column.}
  \label{tab:hier}
  \small
  \setlength{\tabcolsep}{8pt}
  \begin{tabular}{lccc}
    \toprule
    \textbf{Method} & \textbf{L1} & \textbf{L1+L2} & \textbf{Full} \\
    \midrule
    SFT-only & 34.56 & 7.21 & 2.46 \\
    \midrule
    SFT + DPO~\citep{rafailov2023direct} & \textbf{36.39} & \textbf{7.47} & \textbf{2.71} \\
    \addlinespace[2pt]
    SFT + GRPO~\citep{shao2024deepseekmath} & 34.53 & 7.33 & 2.51 \\
    \addlinespace[2pt]
    SFT + SDPO~\citep{hubotter2026reinforcement} & 29.28 & 6.29 & 2.13 \\
    \bottomrule
  \end{tabular}
\end{table}

\paragraph{The generative ranker clears the non-generative baselines by a wide margin.}
\begin{table}[t]
  \centering
  \caption{Non-generative music-recommendation baselines, evaluated with the
    same data split, SID catalog, and full-SID hierarchical Recall@$K$ (\%) as
    the generative models. The SFT anchor is repeated for reference. Every
    generative configuration clears the strongest heuristic by a wide margin,
    so the SFT-vs-post-training comparison in \autoref{tab:main} is made on top
    of a competitive, not a trivial, ranker.}
  \label{tab:baselines}
  \small
  \setlength{\tabcolsep}{8pt}
  \begin{tabular}{lcccc}
    \toprule
    \textbf{Method} & \textbf{R@1} & \textbf{R@5} & \textbf{R@10} & \textbf{R@15} \\
    \midrule
    Global popularity      & 0.45 & 1.03 & 1.65 & 1.98 \\
    Recent history         & 0.23 & 0.85 & 1.53 & 1.83 \\
    Regional popularity    & 0.88 & 2.70 & 3.78 & 4.48 \\
    Item co-occurrence     & 1.10 & 2.13 & 2.80 & 3.23 \\
    \midrule
    SFT-only (generative)  & \textbf{2.46} & \textbf{7.78} & \textbf{11.43} & \textbf{13.91} \\
    \bottomrule
  \end{tabular}
\end{table}

\autoref{tab:baselines} situates these numbers against four standard
non-generative recommenders scored on the identical split and metric. The
strongest heuristic at rank~1 is personalized item co-occurrence ($1.10\%$) and
the strongest at larger cutoffs is regional popularity ($4.48\%$ at R@15); the
SFT anchor alone more than doubles the former ($2.46\%$) and roughly triples the
latter ($13.91\%$). A per-level breakdown is in
Appendix~\autoref{tab:baselines_full}. The comparison of post-training recipes
that follows is therefore a comparison made on top of a ranker that is already
well clear of the collaborative and popularity heuristics, not on top of a
straw-man baseline.

\paragraph{Why the head is the metric that matters here.}
That reallocation is favorable for this product rather than merely a wash. Even
though the model decodes 15 beams internally, users never see 15 raw
predictions: after SID validation, catalog mapping, and downstream
post-processing, the creation surface consumes the \emph{top-ranked} track for
the immediate recommendation decision. R@1 therefore measures the quality of the
item that reaches the user, while R@5/10/15 measure internal candidate coverage,
and ranks 2--15 are intermediate candidates rather than simultaneously displayed
recommendations. Under the serving configuration evaluated here, the modest
coverage loss does not translate into a worse user-visible result---consistent
with the online outcome in \S\ref{sec:exp:online}. We state the scope of the
claim precisely: DPO delivers a \emph{head-quality} improvement, not a uniform
one. Should the surface later expose multiple model-ranked tracks, R@5/10/15
would become product-critical and this trade-off would have to be addressed with
a joint head-quality and coverage objective rather than by selecting on R@1.

\paragraph{Random negatives do not make the preference task trivially easy.}
DPO draws its rejected SID uniformly from the catalog, and most such negatives
differ from the positive already at the coarse L1 genre level, which could make
the preference decision easy enough to be uninformative. We test this directly
with a hard-negative variant that keeps the positive SID's L1 token and
uniformly resamples L2 and L3, so the rejected item is a different track inside
the same genre; everything else is unchanged. Evaluated head-to-head against the
random-negative model on a common held-out set, the hard-negative variant lands
at exactly the same top-1 recall and recovers part of the tail coverage
($3.55 / 10.73 / 15.83 / 18.98$ versus $3.55 / 10.35 / 15.10 / 18.05$ at
R@1/5/10/15), with overlapping intervals at every cutoff. We therefore find no
evidence that random negatives inflate DPO's head advantage, and equally no
evidence that hard negatives improve it.

\subsection{Robustness to SID Configuration}
\label{sec:exp:robust}
The conclusions so far rest on one SID codebook, so we rerun the full four-way
comparison under an alternate configuration.

\paragraph{A different codebook.}
\begin{table}[t]
  \centering
  \caption{Alternate SID configuration. All four recipes are rerun with a
    $512{\times}3$ RQ-KMeans codebook in place of the $256{\times}3$ codebook
    used throughout the paper ($n{=}2{,}048$ evaluation examples per cell).
    Absolute recall drops because the larger identifier space makes supervision
    substantially sparser, but the ordering is unchanged: DPO leads, GRPO sits
    at or below the anchor, and SDPO does not improve on SFT.}
  \label{tab:sid512}
  \small
  \setlength{\tabcolsep}{7pt}
  \begin{tabular}{lcccc}
    \toprule
    \textbf{Method} & \textbf{R@1} & \textbf{R@5} & \textbf{R@10} & \textbf{R@15} \\
    \midrule
    SFT-only    & 0.88 & 2.20 & 3.13 & 3.56 \\
    SFT + DPO   & \textbf{1.03} & \textbf{2.25} & \textbf{3.27} & \textbf{3.91} \\
    SFT + GRPO  & 0.83 & 2.20 & 3.03 & 3.52 \\
    SFT + SDPO  & 0.78 & 2.15 & 2.88 & 3.56 \\
    \bottomrule
  \end{tabular}
\end{table}

We also rerun all four recipes with a $512{\times}3$ RQ-KMeans codebook in place
of the $256{\times}3$ codebook used throughout (\autoref{tab:sid512}). Absolute
recall falls by roughly half. This is expected: the larger identifier space
makes supervision substantially sparser across tokens and rare SID paths. With
only $100$K
post-training examples each first-level token receives roughly half the
examples it does under $256{\times}3$. The $256{\times}3$ configuration is the
better capacity-versus-supervision trade-off. What matters for our claim is that
the ranking is unchanged: DPO leads at every cutoff, GRPO sits at or below the
anchor, and SDPO does not improve on SFT. The
codebook size moves the absolute numbers; it does not move the conclusion.

\begin{figure}[t]\centering
  \includegraphics[width=\textwidth]{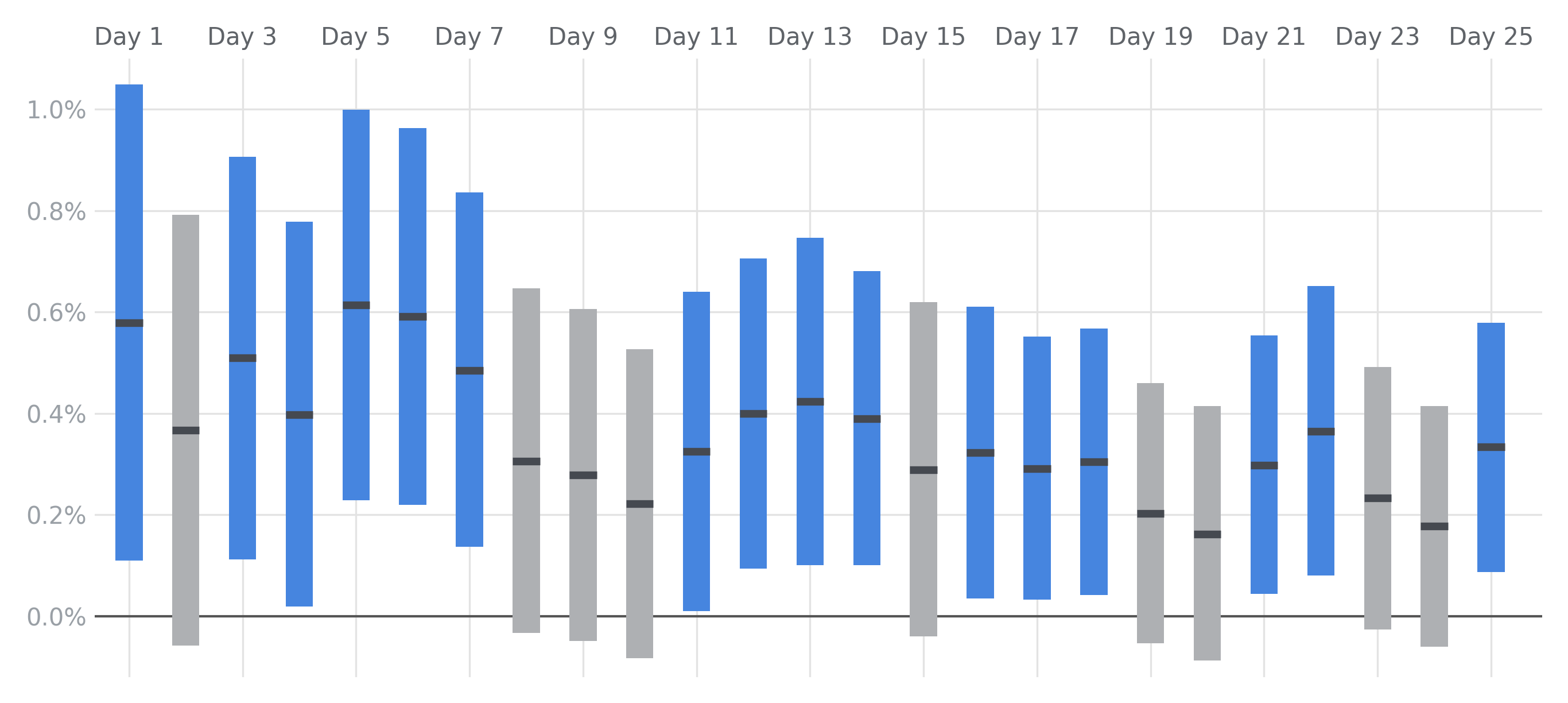}
  \caption{Online A/B test shows consistent metrics wins.}
  \label{fig:online}
\end{figure}

\subsection{Online A/B Test.}
\label{sec:exp:online}
To validate the generative ranking framework beyond offline recall, the DPO-based generative ranker was evaluated on the live music-for-creation surface against the existing ranker over an approximately one-month tracking period, with millions of exposed accounts per arm. As demonstrated in Figure~\ref{fig:online}, the tracking period shows consistent metric wins against the existing model, with the clear majority of days yielding statistically significant positive lifts (blue bars) where the entire confidence interval remains strictly above the 0.0\% baseline. Even on neutral days (grey bars) where the confidence interval intersects the baseline, the point estimates remain strictly positive, demonstrating that the policy introduces no regression risk compared to the highly optimized existing pipeline. For an industrial platform serving hundreds of millions of monthly active users, maintaining a steady relative advantage between +0.2\% and +0.6\% represents a consequential shift in content creation volume, confirming that simple preference optimization via DPO effectively overcomes the sparse collaborative history bottleneck to reliably surface creation-aligned tracks.

\subsection{Why the On-policy Methods Fail}
\label{sec:exp:analysis}

\paragraph{What the anchor's entropy actually looks like.}
\begin{table}[t]
  \centering
  \caption{Policy-entropy and rollout-diversity diagnostics under the shared
    $K{=}8$ training sampler. $H_{\mathrm{tok}}$ is full-vocabulary token
    entropy (nats/token), $H_{\mathrm{seq}}$ the empirical entropy of the
    sampled SID sequences within a group, and $\exp(H_{\mathrm{seq}})$ the
    effective number of distinct sequences. ``Unique rollouts'' and ``unique
    SIDs'' are per-group averages out of $8$. The rollouts are \emph{not}
    duplicates: both methods sample $8.00$ distinct raw rollouts per group. What
    is missing is reward-bearing diversity.}
  \label{tab:entropy}
  \small
  \setlength{\tabcolsep}{5pt}
  \begin{tabular}{lcccccc}
    \toprule
    \textbf{Method} & $H_{\mathrm{tok}}$ & $H_{\mathrm{seq}}$ & $\exp(H_{\mathrm{seq}})$
      & \textbf{Uniq.\ rollouts} & \textbf{Uniq.\ SIDs} & \textbf{Valid-SID rate} \\
    \midrule
    SFT + GRPO & 1.68 & 2.08 & 8.00 & 8.00 & 8.00 & 1.00 \\
    SFT + SDPO & 2.11 & 1.90 & 6.75 & 8.00 & 6.75 & 0.84 \\
    \bottomrule
  \end{tabular}
\end{table}

Both on-policy failures trace back to the SFT anchor, so we begin by measuring
it rather than asserting it. \autoref{tab:entropy} reports, under the shared
$K{=}8$ training sampler, full-vocabulary token entropy, the empirical entropy
of the sampled SID sequences, the effective number of distinct sequences, and
the per-group counts of unique rollouts and unique parsed SIDs. The measurement
sharpens the mechanism we originally proposed. The anchor is indeed
low-entropy---$1.68$ nats/token under GRPO---but the rollouts are \emph{not}
literal duplicates: GRPO samples $8.00$ distinct raw rollouts and $8.00$
distinct valid SIDs per group of eight, and SDPO samples $8.00$ distinct
rollouts of which $6.75$ parse to valid SIDs. The binding constraint is thus not
sample duplication but the absence of \emph{reward-bearing} diversity: the
distinct SIDs a group produces are almost all wrong, or reward-equivalent under
the sparse three-level reward, so the group advantages vanish anyway. The next
two paragraphs trace how that plays out in each objective.

\paragraph{SDPO's self-teacher never separates from its student.}
\begin{figure}[t]\centering
  \includegraphics[width=\textwidth]{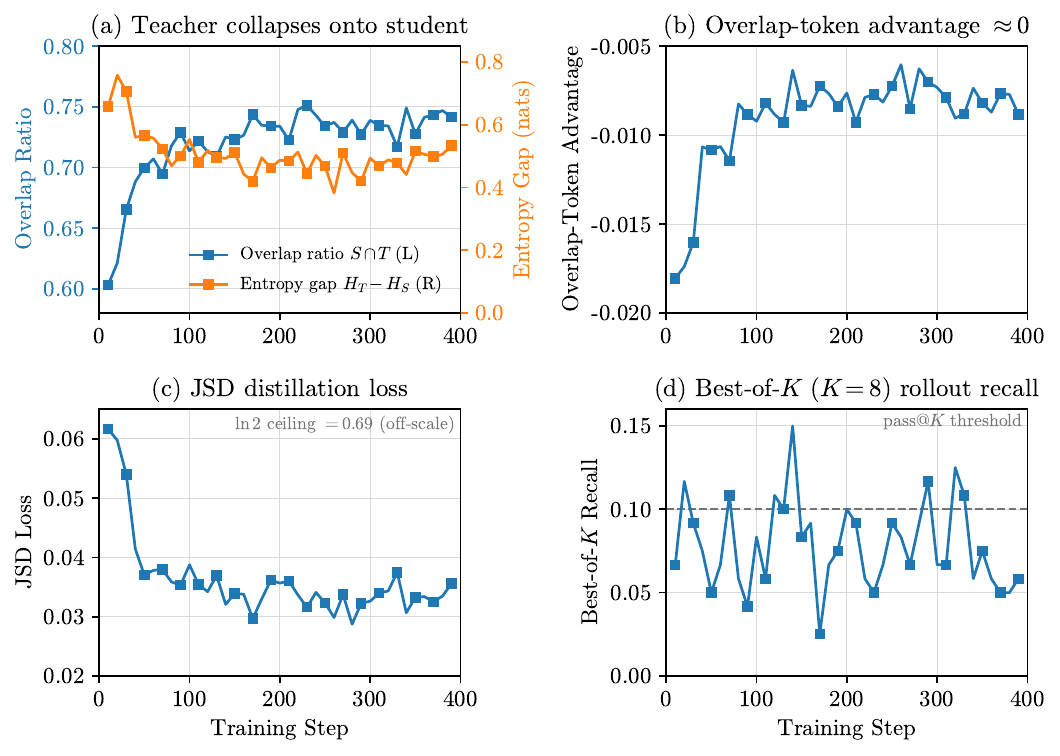}
  \caption{Training Dynamics of SDPO.}
  \label{fig:sdpo_training_dynamics}
\end{figure}
SDPO can only help if the privileged-feedback teacher $T=\pi_{\theta_0}(\cdot\mid x,f_k)$ is both distinguishable from and more informative than the student $S=\pi_\theta(\cdot\mid x)$. The obstacle is structural: the teacher's sole advantage is the feedback block $f_k$ that reveals the chosen track, which the student can never access at its own inference, so distillation transfers only what is learnable without $f_k$ and saturates almost immediately. Every diagnostic in \autoref{fig:sdpo_training_dynamics} confirms this (details in~\autoref{app:training_dynamics}), flattening within the first $100$ steps and then stalling. Conditioning the frozen model on $f_k$ barely perturbs its output, so the teacher collapses onto the student: the top-$k$ overlap ratio rises from $0.60$ to $\sim0.74$ and plateaus, the entropy gap stays (mean $\approx0.51$ nats), and the advantage on the overlap tokens that carry almost all of on-policy distillation's gradient is essentially zero ($\approx-0.009$). The loss therefore sits at only $\sim5\%$ of its $\ln 2$ ceiling from the first step, and exploration cannot rescue it: best-of-$K$ ($K{=}8$) recall stays flat at $\sim7.7\%$. With no usable gradient the policy drifts below the anchor, matching the privileged-teacher collapse reported for on-policy self-distillation~\citep{yang2026self}. This is a teacher-side failure rather than an exploration failure: per \autoref{tab:entropy} SDPO's sampler is the more exploratory of the two ($H_{\mathrm{tok}}=2.11$, $8.00$ unique rollouts, $6.75$ effective valid SIDs at a valid-SID rate of $0.84$), so what is missing is a teacher that says something the student does not already know, not a sampler that produces something new.

\paragraph{GRPO is starved of gradient by the low-entropy anchor.}
\begin{figure}[t]\centering
  \includegraphics[width=\textwidth]{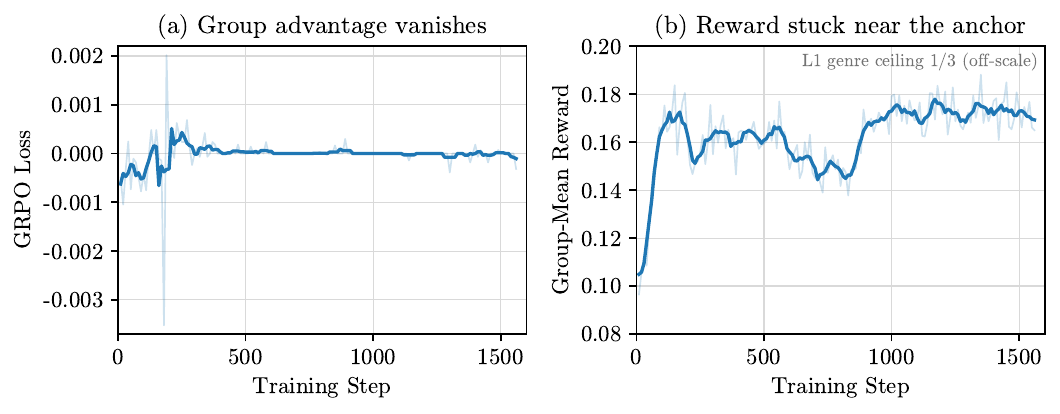}
  \caption{Training Dynamics of GRPO.}
  \label{fig:grpo_training_dynamics}
\end{figure}
GRPO weights each policy-gradient term by the group-normalized advantage, which
is informative only when rollouts within a group differ \emph{in reward}. That
is a strictly stronger requirement than differing as strings, and it is the one
the low-entropy anchor violates. As \autoref{tab:entropy} shows, all eight
rollouts in a group are distinct and all eight parse to valid SIDs; they are
nonetheless almost all wrong, and under the sparse three-level reward the wrong
ones score identically. The within-group reward variance therefore vanishes,
every $\hat A_i\approx0$, and almost no gradient flows. The diagnostics confirm
the consequence (\autoref{fig:grpo_training_dynamics}): the group-mean dense
reward stays flat, well below the genre ceiling, while the GRPO loss is
\emph{exactly zero} in $65\%$ of steps. This persists despite our dense
hierarchical-prefix reward, which was designed precisely to break such ties.
GRPO therefore leaves the policy essentially at the anchor, consistent with its
near-identical offline recall (\autoref{tab:main},~\autoref{tab:hier}).

\paragraph{More rollouts do not fix it.}
\begin{table}[t]
  \centering
  \caption{Rollout-count ablation for GRPO, holding the SFT initialization,
    data, optimizer, learning rate, sampling temperature, and training duration
    fixed. Enlarging the group neither restores policy entropy nor removes the
    degenerate groups: even at $K{=}32$, more than half of all groups assign an
    identical reward to every rollout, so their group-normalized advantages are
    zero by construction and the objective stays at $10^{-4}$ or below.}
  \label{tab:rolloutk}
  \small
  \setlength{\tabcolsep}{8pt}
  \begin{tabular}{cccc}
    \toprule
    \textbf{Rollouts $K$} & \textbf{Avg.\ token entropy} & \textbf{Zero reward-variance groups}
      & \textbf{Avg.\ $|\mathcal{L}_{\mathrm{GRPO}}|$} \\
    \midrule
    4  & 2.243 & 89.6\% & $3.5\times10^{-6}$ \\
    8  & 1.938 & 81.1\% & $1.4\times10^{-4}$ \\
    16 & 1.934 & 69.2\% & $3.2\times10^{-5}$ \\
    32 & 1.563 & 52.8\% & $1.7\times10^{-5}$ \\
    \bottomrule
  \end{tabular}
\end{table}

If the problem were simply too few samples, enlarging the group would solve it.
It does not. We ran a controlled ablation over $K\in\{4,8,16,32\}$ with the SFT
initialization, dataset, optimizer, learning rate, sampling temperature, and
training duration all held fixed (\autoref{tab:rolloutk}). Two things stand out.
First, drawing more samples does not make the underlying policy more
exploratory: average token entropy \emph{falls} monotonically from $2.243$ nats
at $K{=}4$ to $1.563$ at $K{=}32$. Second, and more importantly, the extra
samples largely fail to create reward-effective diversity. The fraction of
groups with exactly zero reward variance decays only from $89.6\%$ to $52.8\%$
as $K$ grows eightfold, so even at $K{=}32$ the majority of groups still assign
every rollout the same reward and contribute an identically zero advantage by
construction. The optimization dynamics follow: the mean objective magnitude
stays at $10^{-4}$ or below at every $K$, with no monotonic increase in the
rollout compute budget. Larger groups occasionally expose reward variation; they neither
recover policy entropy nor sustain a policy gradient.

\paragraph{Nor does any other intervention we tried.}
Rollout count is only one of the levers one would reach for, so we ran five
further interventions on the same anchor---raising temperature to $1.1$ with a
prefix-weighted reward, $5\times$ learning rate over two epochs, nucleus
sampling at top-$p\,{=}\,0.9$, $\beta{=}0.05$ KL/reference regularization, and
an alternate SFT initialization---and none restores GRPO learning
(Appendix~\autoref{tab:grpo_interventions}). The two most instructive are the
failures. Nucleus sampling and KL regularization both succeed at their stated
goal: they raise entropy and drive the share of unique valid top-15 candidates
to essentially $100\%$. Both also collapse exact-SID recall to $0.00\%$. Manufacturing
diversity is easy; manufacturing diversity that the reward can distinguish is
the part that the sparse-reward regime makes hard, and that is the precise sense
in which the low-entropy anchor is the binding constraint.

\subsection{Training and Serving Computational Cost}
\label{sec:exp:cost}
\begin{table}[t]
  \centering
  \caption{Post-training computational cost, measured on a common 10K-example workload with
    identical model parallelism on 64 A100 GPUs. DPO is off-policy and needs one
    forward/backward pass per preference pair; SDPO adds online rollout
    generation plus teacher and student forward passes; GRPO additionally
    computes log-probabilities and losses over all eight rollouts, whereas SDPO
    filters rollouts and typically distills only a selected positive or the
    ground-truth fallback.}
  \label{tab:cost}
  \small
  \setlength{\tabcolsep}{10pt}
  \begin{tabular}{lcc}
    \toprule
    \textbf{Method} & \textbf{GPU-hours} & \textbf{Relative to DPO} \\
    \midrule
    SFT + DPO  & $29.4$   & $1.0\times$ \\
    SFT + SDPO & $196.2$  & $6.7\times$ \\
    SFT + GRPO & $481.75$ & $16.4\times$ \\
    \bottomrule
  \end{tabular}
\end{table}

\begin{table}[t]
  \centering
  \caption{Serving throughput, measured over the 241\,s generation phase of a
    2{,}000-prompt benchmark on 8$\times$A100-80GB with the vLLM backend
    ($n{=}15$ sampled sequences per prompt). All three recipes produce the same
    architecture, so inference computational cost is identical across them. Token throughput
    understates the real rate because each SID output is only ${\sim}5$ tokens
    (\texttt{<|sid\_begin|>}, three SID levels, \texttt{<|sid\_end|>}): the
    workload is prefill/IO-bound, not decode-bound, so sequences/s is the
    meaningful figure.}
  \label{tab:throughput}
  \small
  \setlength{\tabcolsep}{10pt}
  \begin{tabular}{lcc}
    \toprule
    \textbf{Metric} & \textbf{Total} & \textbf{Per GPU} \\
    \midrule
    Prompts/s       & $8.3$   & $1.04$ \\
    Sequences/s     & $124.5$ & $15.6$ \\
    Output tokens/s & ${\sim}620$ & ${\sim}78$ \\
    \bottomrule
  \end{tabular}
\end{table}

The recipe that wins is also, by a wide margin, the computationally cheapest.
\autoref{tab:cost} measures all three post-training methods on a common
10K-example workload under identical model parallelism on 64 A100 GPUs: DPO
requires $29.4$ GPU-hours, SDPO $196.2$ ($6.7\times$), and GRPO $481.75$
($16.4\times$). The ordering is structural rather than incidental. DPO is
off-policy and needs a single forward/backward pass per preference pair. SDPO
adds online rollout generation plus teacher and student forward passes for
distillation. GRPO is the most computationally expensive because it computes policy
log-probabilities and losses over all eight rollouts, whereas SDPO filters the
rollouts and typically distills only a selected positive or the ground-truth
fallback. At the scale of our full runs the same ordering holds, with
wall-clock times of 34\,m on 64 GPUs for DPO, 4\,h\,14\,m on 64 GPUs for SDPO,
and 6\,h\,33\,m on 128 GPUs for GRPO. Taken with \S\ref{sec:exp:offline}, the
on-policy recipes require roughly $7$--$16\times$ more compute than DPO and return nothing for it.

Inference computational cost, by contrast, is identical across the three: all produce the same
architecture with the same expanded vocabulary, and post-training leaves the
serving path untouched (LoRA adapters are merged back before serving).
\autoref{tab:throughput} reports the served throughput on
8$\times$A100-80GB with vLLM over a 2{,}000-prompt benchmark at $n{=}15$
sequences per prompt: $8.3$ prompts/s and $124.5$ candidate sequences/s in
aggregate. The token rate (${\sim}620$/s) looks low only because each SID output
is about five tokens long, so the workload is prefill/IO-bound rather than
decode-bound; sequences/s is the figure that reflects real serving capacity, and
it is what makes beam-width-15 generative ranking feasible on this surface.

\section{Conclusion}
\label{sec:conclusion}

In this work, we showed an industrial study exploring post-training optimization
for an LLM-native music recommendation system tailored for sparse-reward content
creation surfaces. Evaluating three post-training alignment methods: DPO, GRPO,
and SDPO, revealed that only DPO successfully improved upon the SFT baseline,
and that it does so at the decision-critical head of the ranking, consistently
across two SID codebook configurations, and at roughly
$7$--$16\times$ lower computational training cost than the on-policy alternatives. The
mechanism behind the on-policy failures is measurable rather than conjectural:
the low-entropy SFT anchor does not stop the sampler from producing distinct
rollouts, it stops those rollouts from being distinguishable by a sparse reward,
and interventions that manufacture diversity without making it reward-bearing
make matters worse rather than better. Our findings offer a practical default
for sparse-reward generative recommendation: simple preference optimization via
DPO is a stronger and more stable starting point than elaborate on-policy or
distillation-based architectures, and the diagnostics we report---policy
entropy, reward-effective rollout diversity, and teacher--student overlap
advantage---are computationally cheap enough to run before committing to an on-policy recipe.

\section{Limitations}
\label{sec:limitations}
Because the residual quantization hierarchy concentrates most recoverable signal
at the coarse genre level (L1) that SFT already captures, there is limited
headroom for token-level alignment methods to improve performance at deeper
levels of the hierarchy. Besides, these experiments were conducted within a
specific industrial music-for-creation context, and it remains to be seen how
these alignment paradigms generalize to other generative recommendation domains
where reward structures or item identifiers may differ.

Three further scope conditions bound the claim. First, DPO's advantage is a
\emph{head-quality} improvement, not a uniform one: it trades some Recall@5/10/15
coverage for top-1 accuracy, which is the right trade only because the creation
surface consumes a single top-ranked track. A surface that displays several
model-ranked tracks would make the coverage loss product-critical and would call
for a joint head-quality and coverage objective rather than selection on
Recall@1. Second, our conclusion is that DPO is the strongest recipe \emph{among
those we evaluated in this setup}; the negative results for GRPO and SDPO are
diagnoses of a specific regime---a low-entropy anchor with a sparse hierarchical
reward---and should not be read as general verdicts on on-policy post-training.
An anchor with more reward-effective diversity, or a denser reward than exact
SID match permits, could plausibly reverse them, and the diagnostics of
\S\ref{sec:exp:analysis} are what we would use to tell the two situations apart.
Third, although the prompt builder augments along several axes, we did not run a
systematic input- or prompt-ablation study, so the sensitivity of these results
to prompt design remains open. Relatedly, the offline recall numbers come from a
single evaluation run per configuration, so we report no confidence interval on
the size of DPO's head improvement.

\clearpage
\newpage
\bibliographystyle{assets/plainnat}
\bibliography{paper}

\clearpage
\newpage
\beginappendix

\section{Music ID Construction Details}
\label{app:music_id}

\paragraph{Embedding Fusion.}
We evaluate two strategies: (i)~embeddings fine-tuned on user--music engagement events, and (ii)~direct concatenation without engagement tuning. Strategy~(i) consistently outperforms~(ii) on Recall@$k$, confirming that collaborative signals complement content features.

\paragraph{Codebook Configurations.}
We compare $[4096, 2048]$ (2~layers), $[512, 512, 512]$, and $[256, 256, 256]$ (3~layers). The $L{=}3, C{=}256$ configuration achieves $>$95\% codebook utilization with 1--10 items per cluster and minimal distribution skewness.

\paragraph{Vocabulary Expansion.}
The embedding matrix is padded to the nearest multiple of 256 for tensor-core alignment. Each item is encoded as: \texttt{<|sid\_begin|> <|music\_sid\_1\_42|> <|music\_sid\_2\_117|> <|music\_sid\_3\_8|> <|sid\_end|>}.

\section{SID Vocabulary Alignment and SFT Training Details}
\label{app:training}

\autoref{tab:data} summarizes the three data stages described in
\S\ref{sec:exp:setup}; the paragraphs below give the per-stage construction.

\begin{table}[H]
  \centering
  \caption{The three data stages. All examples are derived from logged
    music-creation events on the live creation surface; the post-training /
    evaluation pool is drawn from a 30-day window at up to five samples per
    active user and hash-partitioned by (user, sample index).}
  \label{tab:data}
  \small
  \setlength{\tabcolsep}{5pt}
  \begin{tabular}{@{}ll r >{\raggedright\arraybackslash}p{0.40\textwidth}@{}}
    \toprule
    \textbf{Stage} & \textbf{Unit} & \textbf{Size} & \textbf{Purpose} \\
    \midrule
    SID vocabulary alignment (CPT) & SID sequence & --- & align the new SID tokens with the language backbone \\
    \addlinespace[2pt]
    Supervised fine-tuning & (prompt, next SID) & $12.8$M & learn next-music creation prediction, with answer-conditioned masking \\
    \addlinespace[2pt]
    Post-training / evaluation & (prompt, next SID) & $120$K & $100$K train / $20$K held-out test for DPO, GRPO, and SDPO \\
    \bottomrule
  \end{tabular}
\end{table}

\paragraph{SID vocabulary alignment (continued pre-training).}
  As a vocabulary- and token-alignment step over item identifiers, we introduce
  a continued pre-training (CPT) stage that aligns a Llama-3.2-3B backbone with
  discrete RQ-KMeans semantic identifiers (SIDs). Each item is represented by a
  three-level residually-quantized code, rendered as a sequence of dedicated
  vocabulary tokens
  \verb!<|sid_begin|>...<|sid_end|>!,
  where $(c_1, c_2, c_3)$ index three 256-entry codebooks and the SID tokens are
  added to the tokenizer prior to training. This stage provides a token-level
  warmup for the newly introduced SID vocabulary before supervised fine-tuning.

\paragraph{Supervised fine-tuning (next-music recommendation).}
  We then supervise-fine-tune (SFT) the vocabulary-aligned model on a next-music
  recommendation task: given a user's profile and prior music-creation history,
  predict the RQ-KMeans semantic identifier (SID) of the next track the user will
  create with. Each example is formatted as a three-turn chat. A fixed system
  message frames the task---``You are a professional Music recommendation expert
  who needs to recommend the next possible MUSIC that user might create
  based on the user past creation history. You try to recommend based on
  user profile as well''---followed by a user turn and an assistant turn whose
  target is the SID token sequence
  \verb!<|sid_begin|>...<|sid_end|>!
  of the held-out next track. The user turn is procedurally assembled from (i) a
  user-information block (country, language, gender, age), (ii) an optional list of
  followed artists, and (iii) the user's prior music creations, each annotated by
  post type (e.g., story, reel, feed post), and closes with a natural-language
  prediction instruction. To prevent overfitting to a fixed surface form, the
  prompt builder applies four families of augmentation per example: section-order
  shuffling; phrasing variation, in which section headers, action phrases, and the
  prediction instruction are each sampled from paraphrase pools; section and
  per-item dropout, where followed artists and the creation history are retained
  with probability $0.75$ and $0.80$ respectively and individual items are dropped
  at rate $0.30$; and four interchangeable history-rendering styles (separate,
  interleaved, pure-sequence, and grouped-by-action). The target SID is removed
  from the history (answer-conditioned masking) to preclude label leakage. Samples
  are drawn from logged music creations yielding
  $12.8\text{M}$ training examples.

\subsection{SFT Template}
\begin{lstlisting}[float=ht,
    caption={SFT chat-prompt skeleton for next-music recommendation. Bracketed
      tags denote chat roles; sections in the user turn are order-shuffled, and
      headers/phrasings are sampled from paraphrase pools.},
    label={lst:sft-prompt}]
  [system] You are a professional Music recommendation expert who needs to
           recommend the next possible MUSIC that user might create
           based on the user past creation history. You try to recommend based on
           user profile as well

  [user]   # User Information
           User country: {country}
           User language: {language}
           User gender: {gender}
           User age: {age}

           # Artists the user follows                  (kept w.p. 0.75)
           {artist_1}, {artist_2}, ...

           # <prior-creation history>                  (kept w.p. 0.80; rendered in
           The user created a {post_type} with {SID}.   one of 4 styles; per-item
           ...                                          drop rate 0.30)

           Predict the next music the user will create with:   (sampled paraphrase)

  [assistant]
           {SID}        # = <|sid_begin|><|music_sid_1_{c1}|><|music_sid_2_{c2}|><|music_sid_3_{c3}|><|sid_end|>
\end{lstlisting}

\section{Post-Training Methods}\label{sec:post-train}

\subsection{Direct Preference Optimization (DPO)}
Direct Preference Optimization~\citep{rafailov2023direct} consumes
$(x,y^{+},y^{-})$ triples in which the \emph{chosen} $y^{+}$ is the ground-truth
SID and the \emph{rejected} $y^{-}$ is a randomly sampled SID, minimizing the
sigmoid preference loss against the frozen reference $\pi_{\theta_0}$,
\begin{equation}
\begin{split}
\mathcal{L}_{\mathrm{DPO}}=-\log\sigma\Big(
&\beta\log\tfrac{\pi_\theta(y^{+}\mid x)}{\pi_{\theta_0}(y^{+}\mid x)}\\[-1pt]
&-\beta\log\tfrac{\pi_\theta(y^{-}\mid x)}{\pi_{\theta_0}(y^{-}\mid x)}\Big),
\end{split}
\label{eq:dpo}
\end{equation}
with strength $\beta$. The reward is implicit in the log-ratio, so DPO supplies a
single \emph{off-policy, sequence-level} preference: it cannot attribute the
outcome to a specific SID level (genre vs.\ style vs.\ variant).

\paragraph{Negative sampling and its bias.}
The rejected SID is drawn uniformly at random from the catalog, which carries a
known bias: because the $256{\times}3$ codebook spreads the catalog across 256
L1 genre clusters, a uniformly drawn negative differs from the positive already
at L1 with high probability, so most preference pairs are separable at the
coarsest level and the objective may be easier than the evaluation setting
warrants. \S\ref{sec:exp:offline} reports the controlled same-L1 hard-negative
ablation that tests this directly; it changes neither the R@1 result nor our
conclusion, but the bias is a property of the construction and we document it
rather than leave it implicit.

\subsection{Group Relative Policy Optimization (GRPO)}
Group Relative Policy Optimization~\citep{shao2024deepseekmath} draws a group of
$G$ on-policy rollouts $\{\hat{y}_i\}_{i=1}^{G}$ per prompt, scores each with a
reward $R_i$, and weights the policy gradient by the group-normalized advantage,
\begin{equation}
\begin{aligned}
\hat{A}_i&=\frac{R_i-\mu_R}{\sigma_R},\\
\mathcal{L}_{\mathrm{GRPO}}&=-\sum_{i=1}^{G}\hat{A}_i\,\log\pi_\theta(\hat{y}_i\mid x),
\end{aligned}
\label{eq:grpo}
\end{equation}
with $\mu_R,\sigma_R$ the group mean and standard deviation of the rewards. This
provides an outcome reward, but the signal vanishes whenever no rollout in the
group is correct---the dominant cold-start regime---since the $R_i$ are then
identical, every $\hat{A}_i{=}0$, and no gradient flows.

\subsection{Self-Distillation Policy Optimization (SDPO)}
\label{sec:method:sdpo}

Self-Distillation Policy Optimization is a
recently emerging idea~\citep{lu2025onpolicydistillation,agarwal2024policy} in
which the model learns from a teacher derived from itself rather than an external
reward model. We adapt SDPO to music ranking by conditioning the same model on engagement feedback (which tracks were used, interaction patterns) to construct a self-teacher that supplies dense, token-level credit assignment across the autoregressive ID sequence without an external teacher, reward model, or handcrafted reward function. In SDPO, it keeps the on-policy exploration of GRPO but replaces the scalar
policy-gradient objective with a dense, token-level distillation target produced
by the model itself. For each prompt $x$ with label $y$, the student draws
$K{=}8$ rollouts $\hat{y}_k\sim\pi_\theta(\cdot\mid x)$ (temperature $0.8$,
$p{=}0.95$). The teacher is the \emph{frozen} SFT model $\pi_{\theta_0}$
conditioned on a textual feedback block $f_k$ that reveals which track the user
chose (template in App.~\ref{app:training}); since teacher and student share
weights, the teacher needs no extra parameters---it is the model ``knowing the
answer'' teaching the model that does not.

\paragraph{Reward-weighted distillation objective.}
Over the SID token positions we minimize the Jensen--Shannon divergence between
student $S=\pi_\theta(\cdot\mid x)$ and teacher $T=\pi_{\theta_0}(\cdot\mid x,f_k)$
(with $M{=}\tfrac12(S{+}T)$, $\mathrm{JSD}=\tfrac12\mathrm{KL}(S\|M)+\tfrac12\mathrm{KL}(T\|M)$),
on temperature-softened logits ($\tau{=}2.0$) over the student's top-$100$ tokens;
JSD is symmetric and bounded, stabilizing distillation when the frozen teacher and
drifting student disagree. To keep the objective correctness-driven, each rollout
is weighted by its advantage so only rollouts beating the group mean pull the
policy:

\begin{equation}
w_k=\max\!\big(0,\,R(\hat{y}_k,y)-\bar{R}\big),\quad
\bar{R}=\tfrac{1}{K}\sum\nolimits_{j}R(\hat{y}_j,y),
\label{eq:adv}
\end{equation}
\begin{equation}
\mathcal{L}_{\mathrm{SDPO}}(x)=\frac{1}{\sum_k w_k}\sum_{k=1}^{K} w_k\,
\mathrm{JSD}\big(\pi_\theta(\cdot\mid x)\,\big\|\,\pi_{\theta_0}(\cdot\mid x,f_k)\big),
\label{eq:sdpo}
\end{equation}
with the dense reward $R$. Two stabilizers matter:
(i) a \emph{ground-truth fallback}---when $\sum_k w_k{=}0$ (no rollout beats the
mean, the cold-start regime that also stalls GRPO) we instead distill the label
$y$ itself, so every step carries a gradient toward a correct SID; and (ii) a
\emph{frozen-SFT anchor}---holding the teacher fixed at $\pi_{\theta_0}$ pulls the
student toward ``what SFT would predict if it knew the answer'' without drifting
below it, whereas a self-tracking teacher lets the policy collapse.

\paragraph{Dense Hierarchical-Prefix Reward}
The reward must reflect RQ-KMeans' hierarchy and must be dense enough to break
ties among the mostly-wrong rollouts that dominate early training. It is defined
as the fraction of the SID's leading levels that match the label,
\begin{equation*}
R(\hat{y},y)=\frac{1}{L}\sum_{\ell=1}^{L}\prod_{j=1}^{\ell}\mathbbm{1}\big[\hat{y}^{j}=y^{j}\big]
\;\in\;\Big\{0,\tfrac{1}{3},\tfrac{2}{3},1\Big\},
\end{equation*}
i.e.\ the length of the correct prefix divided by $L$. Once a level mismatches,
deeper levels score zero even if their integer codes happen to coincide, since
under residual quantization such coincidences are not semantic agreement. This
reward is identical to the Hierarchical Recall used at evaluation
(\S\ref{sec:method:sid}), removing any train/test objective mismatch, and unlike
binary exact-match it assigns partial credit so the advantage weights of
Eq.~\eqref{eq:adv} are informative long before any rollout is fully correct.

\subsection{Training Parameters}
\label{app:hyperparams}

\begin{table}[t]
\centering
\small
\caption{Training hyperparameters for the three post-training methods.
All start from the same SFT-merged Llama-3.2-3B music-SID checkpoint
$\pi_{\theta_0}$ and share the optimizer/schedule block; ``--'' denotes not
applicable.}
\label{tab:hyperparams}
\setlength{\tabcolsep}{6pt}
\begin{tabular}{lccc}
  \toprule
  \textbf{Hyperparameter} & \textbf{DPO} & \textbf{GRPO} & \textbf{SDPO} \\
  \midrule
  \multicolumn{4}{l}{\emph{Shared}} \\
  Base model & \multicolumn{3}{c}{Llama-3.2-3B + music SID ($\pi_{\theta_0}$)} \\
  Optimizer & \multicolumn{3}{c}{AdamW ($\beta_1{=}0.9,\beta_2{=}0.999,\epsilon{=}10^{-8}$)} \\
  LR schedule & \multicolumn{3}{c}{cosine, $10\%$ warmup} \\
  Weight decay & \multicolumn{3}{c}{$0.01$} \\
  Grad clip & \multicolumn{3}{c}{$0.9$} \\
  Epochs / precision & \multicolumn{3}{c}{$1$ / bf16} \\
  LoRA ($r$/$\alpha$/dropout) & \multicolumn{3}{c}{$64$ / $128$ / $0.05$} \\
  LoRA modules & \multicolumn{3}{c}{q,k,v,o,gate,up,down} \\
  \midrule
  \multicolumn{4}{l}{\emph{Optimization}} \\
  Learning rate & $5{\times}10^{-6}$ & $2{\times}10^{-5}$ & $5{\times}10^{-6}$ \\
  Per-device batch & $4$ & $2$ & $4$ \\
  Grad accumulation & $1$ & $2$ & $1$ \\
  Hosts (8$\times$A100-80GB) & $8$ & $16$ & $8$ \\
  Max seq.\ length & $8192$ & $4096{+}64$ & $8192$ \\
  \midrule
  \multicolumn{4}{l}{\emph{Objective}} \\
  Objective & DPO (sigmoid) & GRPO & JSD distill. \\
  KL / $\beta$ & $0.1$ & $0.0$ & -- \\
  Reward / pairs & GT vs.\ rand.\ & SID acc. & hier.-prefix \\
  Rollouts / group $K$ & -- & $8$ & $8$ \\
  Sampling temp. & -- & $1.0$ & $0.8$ (top-$p\,0.95$) \\
  Adv.\ weighting & -- & group-norm & adv.\ + GT fallback \\
  JSD $\beta$/top-$k$/$\tau$ & -- & -- & $0.5$ / $100$ / $2.0$ \\
  Teacher & -- & -- & frozen SFT ($\alpha{=}0$) \\
  Privileged expl. & -- & -- & yes ($<3$ creations) \\
  \bottomrule
\end{tabular}
\end{table}

\paragraph{Cold-Start Threshold.}
Users with $<3$ creations in the 30-day window receive the privileged prefix. This threshold matches the minimum history for $>$10\% pass@$K$ ($K{=}8$) without guidance.

\begin{table}[t]
  \centering
  \caption{Post-training approaches for Music ID generation.}
  \label{tab:method_comparison}
  \small
  \begin{tabular}{lcc}
    \toprule
    & \textbf{DPO} & \textbf{Self-Distillation} \\
    \midrule
    Supervision & Item-level & Token-level \\
    Credit assignment & Uniform & Dense, per-token \\
    Feedback & Binary preference & Engagement + solutions \\
    Sampling & Off-policy & On-policy \\
    Extra parameters & None & None \\
    \bottomrule
  \end{tabular}
\end{table}

\section{Training Dynamics Metrics}
\label{app:training_dynamics}

Following~\citet{li2026rethinking}, we monitor three token-level diagnostics of
the distillation signal, all evaluated over the student's on-policy rollout
positions with the top-$k$ ($k{=}100$) sets
$S_t^{(p)}=\mathrm{TopK}(p_t,k)$ and $S_t^{(q)}=\mathrm{TopK}(q_t,k)$, where
$p_t=\pi_\theta(\cdot\mid x,\hat y_{<t})$ is the student and
$q_t=\pi_{\theta_0}(\cdot\mid x,f_k,\hat y_{<t})$ the frozen feedback-conditioned
teacher at step $t$:

\begin{itemize}
  \item \textbf{Overlap ratio.}
  $\mathcal{M}_{\mathrm{overlap}}=\mathbb{E}_t\!\big[\,|S_t^{(p)}\cap S_t^{(q)}|/k\,\big]$
  is the average fraction of the student's top-$k$ tokens that also appear in the
  teacher's top-$k$. A value near $1$ means the student already covers the
  teacher's support, so the teacher proposes nothing new; a low value signals a
  genuine \emph{mode mismatch} the student can still learn from. It climbs from
  $0.60$ to $\sim0.74$ and plateaus, i.e.\ the student rapidly absorbs the little
  the teacher offers.

  \item \textbf{Overlap-token advantage.}
  Restricted to the intersection $S_t^{(p)}\cap S_t^{(q)}$, let $\bar p_t,\bar q_t$
  be $p_t,q_t$ renormalized over that set; the per-token advantage is
  $A_t(v)=\bar p_t(v)\big(\log\bar q_t(v)-\log\bar p_t(v)\big)$ and we report
  $\mathcal{M}_{\mathrm{adv}}=\mathbb{E}_t\!\big[\tfrac{1}{|S_t^{(p)}\cap S_t^{(q)}|}\sum_{v}A_t(v)\big]$.
  This isolates the gradient-carrying part of the loss: $\approx 0$ means the
  teacher reallocates essentially no probability mass relative to the student on
  the shared tokens, while a large negative value would indicate an overconfident
  student. It sits at $\approx-0.009$ throughout, confirming the teacher adds
  almost no usable signal.

  \item \textbf{Entropy gap.}
  $\Delta H_t=|H(q_t)-H(p_t)|$ measures how differently the two policies spread
  their mass over the same visited states; it converges toward $0$ once the
  student matches the teacher's uncertainty profile. It stays small and flat
  (mean $\approx0.5$ nats), consistent with the teacher collapsing onto the
  student rather than steering it toward a sharper, more informative distribution.
\end{itemize}

\section{Additional Ablations}
\label{app:ablations}

\paragraph{Interventions on GRPO.}
\autoref{tab:grpo_interventions} gives the full result of the five interventions
summarized in \S\ref{sec:exp:analysis}. All start from the same SFT anchor and
are otherwise configured identically to the baseline GRPO run of
\autoref{tab:main}. The two entropy-maximizing interventions (nucleus sampling
at top-$p\,{=}\,0.9$ and $\beta{=}0.05$ KL/reference regularization) are the
informative ones: both achieve the diversity they were introduced to produce and
both drive exact-SID recall to zero, which is the sharpest available evidence
that the constraint is reward-bearing diversity rather than raw sampling
diversity.

\begin{table}[t]
  \centering
  \caption{Five interventions on GRPO, all launched from the same SFT anchor and
    otherwise identical configuration. None restores GRPO learning: the
    interventions that keep the decoder well-behaved land on the anchor, and the
    two that maximize candidate diversity (nucleus sampling, KL regularization)
    produce near-total unique candidates yet zero exact-SID recall---diverse
    candidates are simply not reward-bearing under a sparse three-level SID
    reward. Recall values are exact-match R@1/5/10/15 (\%).}
  \label{tab:grpo_interventions}
  \small
  \setlength{\tabcolsep}{4pt}
  \begin{tabular}{@{}%
    >{\raggedright\arraybackslash}p{0.21\textwidth}%
    >{\raggedright\arraybackslash}p{0.19\textwidth}%
    >{\raggedright\arraybackslash}p{0.30\textwidth}%
    >{\raggedright\arraybackslash}p{0.24\textwidth}@{}}
    \toprule
    \textbf{Configuration} & \textbf{What was varied} & \textbf{Results} & \textbf{Conclusion} \\
    \midrule
    SFT-only & no post-training
      & $2.46 / 7.78 / 11.43 / 13.91$
      & baseline anchor \\
    \addlinespace[3pt]
    SFT + GRPO & baseline GRPO ($K{=}8$, $T{=}1.0$)
      & $2.51 / 7.83 / 11.53 / 13.93$
      & essentially tied with SFT \\
    \addlinespace[3pt]
    $K{=}16$, $T{=}1.1$, prefix-weighted reward & rollout count, temperature, reward shaping
      & $2.46 / 7.73 / 11.39 / 13.97$
      & more rollout diversity does not improve ranking quality \\
    \addlinespace[3pt]
    $5{\times}$ LR, 2 epochs & optimization strength, training duration
      & $2.45 / 7.84 / 11.35 / 13.95$; L1 $=34.49$
      & stronger optimization does not restore learning \\
    \addlinespace[3pt]
    $K{=}16$, $T{=}1.1$, top-$p\,{=}\,0.9$ & nucleus sampling
      & $0.00 / 0.00 / 0.00 / 0.00$; ${\approx}100\%$ unique valid top-15 candidates
      & diverse candidates are not reward-bearing \\
    \addlinespace[3pt]
    $K{=}16$, $T{=}1.1$, $\beta{=}0.05$ & KL / reference regularization
      & $0.00 / 0.00 / 0.00 / 0.00$; train entropy mean $1.172$, final $1.057$
      & higher entropy does not translate into exact-SID reward \\
    \addlinespace[3pt]
    Alternate SFT initialization & initialization checkpoint
      & $0.44 / 1.32 / 2.29 / 2.93$; train reward mean $0.011$; final clipped ratio $94.1\%$
      & initialization changes behavior but yields no stable GRPO learning \\
    \bottomrule
  \end{tabular}
\end{table}

\paragraph{Per-level baseline results.}
\autoref{tab:baselines_full} expands the non-generative baselines of
\autoref{tab:baselines} to every SID level. The ``L$\ell$ independent'' rows
score each level on its own and are therefore optimistic---under residual
quantization a level-$\ell$ code is only meaningful given a correct
prefix---while the hierarchical rows are the numbers comparable to
\autoref{tab:hier}. The gap between them (e.g.\ regional popularity at $16.18\%$
L1-independent R@15 versus $4.48\%$ full-SID hierarchical R@15) is itself a
measure of how much of the difficulty lives in getting the whole prefix right.

\begin{table}[H]
  \centering
  \caption{Per-level breakdown of the non-generative baselines, Recall@$K$
    (\%). ``L$\ell$ independent'' scores level $\ell$ on its own; the
    hierarchical rows require the whole prefix to match and are the numbers
    comparable to \autoref{tab:hier}. Regional popularity is the strongest
    baseline at large cutoffs, item co-occurrence the strongest at rank~1, and
    both remain far below every generative configuration.}
  \label{tab:baselines_full}
  \small
  \setlength{\tabcolsep}{7pt}
  \begin{tabular}{llcccc}
    \toprule
    \textbf{Baseline} & \textbf{Level} & \textbf{R@1} & \textbf{R@5} & \textbf{R@10} & \textbf{R@15} \\
    \midrule
    \multirow{5}{*}{Global popularity}
      & L1 independent        & 0.55 & 2.58 & 5.40 & 8.68 \\
      & L2 independent        & 1.23 & 4.58 & 7.78 & 10.10 \\
      & L3 independent        & 0.78 & 3.48 & 7.25 & 10.38 \\
      & L1+L2 hierarchical    & 0.45 & 1.03 & 1.65 & 2.00 \\
      & Full SID hierarchical & 0.45 & 1.03 & 1.65 & 1.98 \\
    \midrule
    \multirow{5}{*}{Recent history}
      & L1 independent        & 0.55 & 2.80 & 5.33 & 8.00 \\
      & L2 independent        & 0.73 & 4.28 & 7.80 & 10.03 \\
      & L3 independent        & 0.80 & 3.30 & 7.00 & 10.00 \\
      & L1+L2 hierarchical    & 0.23 & 0.85 & 1.53 & 1.85 \\
      & Full SID hierarchical & 0.23 & 0.85 & 1.53 & 1.83 \\
    \midrule
    \multirow{5}{*}{Regional popularity}
      & L1 independent        & 1.23 & 6.90 & 11.58 & 16.18 \\
      & L2 independent        & 1.38 & 5.30 & 9.23 & 11.80 \\
      & L3 independent        & 1.48 & 6.23 & 10.50 & 15.70 \\
      & L1+L2 hierarchical    & 0.88 & 2.73 & 3.85 & 4.58 \\
      & Full SID hierarchical & 0.88 & 2.70 & 3.78 & 4.48 \\
    \midrule
    \multirow{5}{*}{Item co-occurrence}
      & L1 independent        & 1.70 & 4.50 & 7.45 & 10.60 \\
      & L2 independent        & 1.25 & 4.60 & 8.13 & 10.48 \\
      & L3 independent        & 0.78 & 3.33 & 6.98 & 10.18 \\
      & L1+L2 hierarchical    & 1.10 & 2.13 & 2.80 & 3.25 \\
      & Full SID hierarchical & 1.10 & 2.13 & 2.80 & 3.23 \\
    \bottomrule
  \end{tabular}
\end{table}

\end{document}